\documentclass[lettersize,journal]{IEEEtran}
\usepackage[T1]{fontenc}
\usepackage{cite}
\usepackage{amsmath,amssymb,amsfonts,amsthm}
\usepackage{graphicx}
\usepackage{url}
\usepackage{array}
\usepackage{booktabs}
\usepackage{multirow}
\usepackage{xcolor}
\usepackage{tikz}
\usetikzlibrary{arrows.meta,positioning,fit,calc,decorations.pathreplacing}
\usepackage[hidelinks]{hyperref}

\newtheorem{proposition}{Proposition}
\newtheorem{lemma}{Lemma}
\newtheorem{corollary}{Corollary}
\theoremstyle{definition}
\newtheorem{definition}{Definition}
\newtheorem{example}{Example}

\newcommand{\1}{\mathbf{1}}
\newcommand{\ps}{p^\ast}
\newcommand{\pit}{\pi_{\mathrm{tgt}}}

\newcommand{\qtr}{q_{\mathrm{tr}}}
\begin{document}
\bstctlcite{BSTcontrol}

\title{Shortcut Learning From Sampled Candidate Lists in Temporal Link Prediction}

\author{Nipun~Bansal%
\thanks{This work has been submitted to the IEEE for possible publication. Copyright may be transferred without notice, after which this version may no longer be accessible.}%
\thanks{N. Bansal is an Assistant Professor with the Department of Computer Science and Engineering, Delhi Technological University, Delhi 110042, India (e-mail: nipunbansal@dtu.ac.in; ORCID: 0000-0002-3267-0450).}}

\markboth{Preprint}%
{Bansal: Shortcut Learning From Sampled Candidate Lists in Temporal Link Prediction}

\maketitle

\begin{abstract}
Temporal link predictors are trained against sampled negatives and evaluated on sampled candidate lists, and both samplers shape what a ranker learns. In this paper, we study both on the Temporal Graph Benchmark (TGB), whose lists draw up to half of their negatives from the past destinations of the source. These lists can reveal their own answer, because for a source with a long history, every list holds the same number of historical negatives, and hence a positive that the source has visited before adds one more. An audit confirms this on every query of four shipped test files. We then train log-linear, multilayer perceptron (MLP), list-aware, and DyGFormer rankers. Historical training negatives give the log-linear and MLP rankers an offset that the lists of tgbl-review and tgbl-comment reward and uniform lists penalize. Subtracting the log sampling probability removes this offset for the MLP but only in part for the log-linear ranker. A list-aware ranker trained on TGB-style lists learns their composition as a shortcut, and on lists that hide it, its mean reciprocal rank on the affected repeat positives falls by up to 66.6 points. To remove this shortcut, we propose a generator that fixes the number of historical candidates, with the positive included, and gives the list a closed-form posterior. A list-aware ranker trained on its lists keeps its accuracy on both kinds of lists. An MLP matches this ranker without training on whole lists when its negatives and scores are both corrected for their sampling probabilities.
\end{abstract}


\section{Introduction}\label{sec:intro}
\IEEEPARstart{A}{} temporal link predictor scores the possible destinations of a source node at a query time. During training, the observed destination is compared with a few sampled negatives, whereas during evaluation, it is compared with a fixed list of sampled candidates. Since uniform negatives are generally easy to rank, benchmark designers and model builders have turned to historical negatives, that is, destinations that the source has interacted with before~\cite{poursafaei2022edgebank}. The Temporal Graph Benchmark (TGB)~\cite{huang2023tgb} draws up to half of the negatives of each test list from the history of the source. Recently, training methods have also started to draw hard negatives from this history~\cite{gao2024ens,chen2024curnm,jiang2026atnsf}. Hence, a ranker is shaped twice by sampling, first by the negatives on which it is trained and then by the lists on which it is scored.

It is already known that a sampled softmax with a nonuniform proposal learns a shifted score unless the log of the proposal is subtracted from each logit~\cite{bengio2008adaptive,jean2015large,yi2019sampling,menon2021logit}. For temporal graphs, Yu and Ha showed that a sampled list is ranked best by the true probability divided by the inclusion probability of the sampler~\cite{yu2026allentity}. Zhang et al. derived the offset between the training and evaluation samplers in general form~\cite{zhang2026blind}. However, these analyses treat a list as a set of independently included candidates. In contrast, the generator that TGB ships fixes the number of historical negatives in each list once the history of the source is long enough. It has not been investigated what such a list reveals about its answer, or what a ranker learns from lists of this kind.

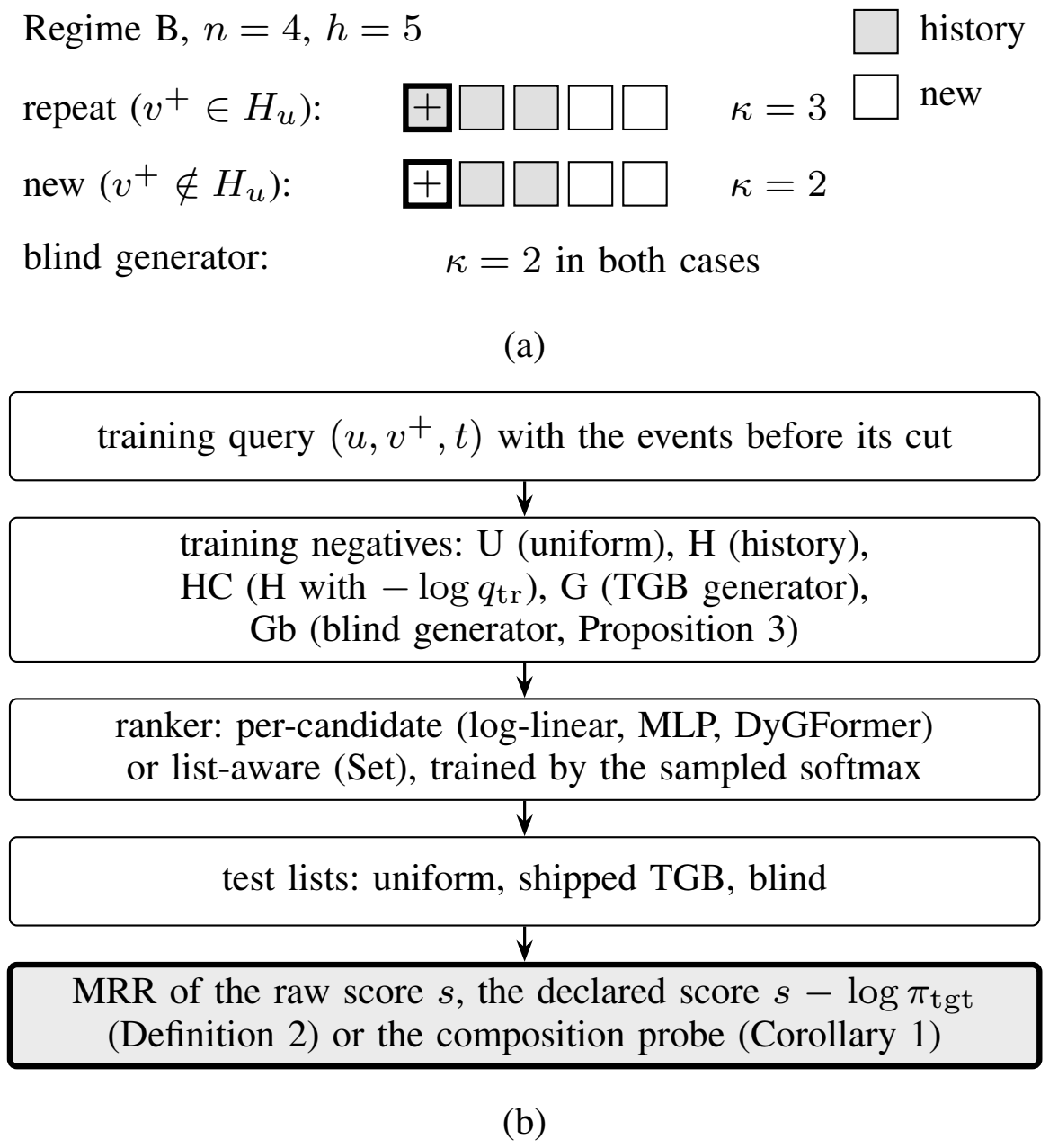
\begin{figure}[!t]
\centering
\begin{tikzpicture}[font=\footnotesize, x=1mm, y=0.8mm,
  hb/.style={draw, fill=black!12, minimum width=3.2mm, minimum height=3.2mm, inner sep=0},
  nb/.style={draw, fill=white, minimum width=3.2mm, minimum height=3.2mm, inner sep=0},
  pb/.style={draw, very thick, minimum width=3.2mm, minimum height=3.2mm, inner sep=0}]
\node[anchor=west] at (0,24) {Regime B, $n=4$, $h=5$};
\node[anchor=west] at (0,17) {repeat ($v^+\in H_u$):};
\node[pb, fill=black!12] at (31,17) {$+$};
\foreach \i in {1,2} {\node[hb] at (31+4*\i,17) {};}
\foreach \i in {3,4} {\node[nb] at (31+4*\i,17) {};}
\node[anchor=west] at (52,17) {$\kappa=3$};
\node[anchor=west] at (0,10) {new ($v^+\notin H_u$):};
\node[pb] at (31,10) {$+$};
\foreach \i in {1,2} {\node[hb] at (31+4*\i,10) {};}
\foreach \i in {3,4} {\node[nb] at (31+4*\i,10) {};}
\node[anchor=west] at (52,10) {$\kappa=2$};
\node[anchor=west] at (0,3) {blind generator:};
\node[anchor=west] at (31,3) {$\kappa=2$ in both cases};
\node[hb] at (64,24) {}; \node[anchor=west] at (66,24) {history};
\node[nb] at (64,18) {}; \node[anchor=west] at (66,18) {new};
\end{tikzpicture}\\[0.5mm]{\footnotesize (a)}\\[2mm]
\begin{tikzpicture}[font=\footnotesize, node distance=2.6mm,
  box/.style={draw, rounded corners=1.5pt, align=center, inner sep=2.5pt, minimum height=6.5mm, text width=74mm, fill=white},
  new/.style={box, very thick, fill=black!8},
  ar/.style={-{Stealth[length=1.6mm]}, semithick}]
\node[box] (q) {training query $(u,v^+,t)$ with the events before its cut};
\node[box, below=of q] (s) {training negatives: U (uniform), H (history),\\HC (H with $-\log\qtr$), G (TGB generator),\\Gb (blind generator, Proposition~\ref{prop:blind})};
\node[box, below=of s] (r) {ranker: per-candidate (log-linear, MLP, DyGFormer)\\or list-aware (Set), trained by the sampled softmax};
\node[box, below=of r] (l) {test lists: uniform, shipped TGB, blind};
\node[new, below=of l] (sc) {MRR of the raw score $s$, the declared score $s-\log\pit$\\(Definition~\ref{def:declared}) or the composition probe (Corollary~\ref{cor:probe})};
\draw[ar] (q) -- (s); \draw[ar] (s) -- (r); \draw[ar] (r) -- (l); \draw[ar] (l) -- (sc);
\end{tikzpicture}\\[0.5mm]{\footnotesize (b)}
\caption{(a) Lists of the TGB generator for a source with more than $n/2$ past destinations (regime B), for a repeat and for a new positive (bold), where $\kappa$ counts the historical candidates. (b) The training samplers, rankers, test lists, and scores compared in this paper.}\label{fig:gen}
\end{figure}

In this paper, we show that a TGB list can reveal whether its positive is a repeat, and we study what rankers learn from it. Consider a user who has commented on 30 threads, and a candidate list with 20 negatives for this user. The generator puts 10 past threads of the user among the negatives. Hence, a list holds 11 past threads when the true thread is one of them and 10 otherwise (Fig.~\ref{fig:gen}(a)). A ranker that counts these threads knows which group to rank first, and a ranker that is trained on such lists can learn to count them. This is a case of shortcut learning~\cite{geirhos2020shortcut}, in which a model relies on a cue that works on the benchmark but not beyond it. Here, the count reveals the answer through the generator and not through the behavior of the user. To address this issue, we first prove the leak and audit the shipped files for it. We then propose a generator that removes the leak by fixing the number of historical candidates instead, with the positive included. Further, we train log-linear, multilayer perceptron (MLP), list-aware, and DyGFormer~\cite{yu2023dyglib} rankers with uniform, historical, corrected, and generator-drawn negatives. The rankers are scored on uniform, shipped, and composition-blind lists (Fig.~\ref{fig:gen}(b)).

To summarize, the main contributions of this paper are as follows.
\begin{enumerate}[\IEEEsetlabelwidth{3)}\setlength{\IEEElabelindent}{0pt}]
\item \emph{A composition leak in the lists of TGB} (Sections~\ref{sec:theory} and~\ref{sec:audit}). We prove that, for sources with long histories, the number of historical candidates in a list tells whether the positive is a repeat (Proposition~\ref{prop:comp}). An audit confirms this identity on every query of four shipped test files, and a model-free probe that reads this number gains up to 3.42 points of mean reciprocal rank (MRR) over the better of always ranking the historical group first or always last.
\item \emph{Composition-blind generators} (Section~\ref{sec:theory}). We propose generators that fix the number of candidates per stratum in advance. This hides the composition and gives the list a closed-form posterior (Propositions~\ref{prop:blind} and~\ref{prop:strata}). On their lists, the best ranking is per-candidate, and a ranker trained on them also learns this ranking (Corollary~\ref{cor:train}).
\item \emph{What rankers learn from sampled negatives and lists} (Section~\ref{sec:exp}). On uniform lists, the log sampling-probability correction recovers uniform training for the MLP and DyGFormer, but not for the misspecified log-linear ranker. A list-aware ranker trained on the lists of the TGB generator learns the composition shortcut. On the repeat positives of tgbl-comment with long source histories, its MRR is 77.70 on shipped but only 11.13 on blind lists, whereas training on blind lists keeps its accuracy on both. In addition, an MLP with corrected historical negatives and the declared target is as accurate without whole lists.
\end{enumerate}
Here, Lemma~\ref{lem:offset}, Proposition~\ref{prop:post}, and Corollary~\ref{cor:gap} are known in general form~\cite{gutmann2010nce,ma2018nce,yu2026allentity,zhang2026blind}, and we state them for the TGB case. The rest of the paper is organized as follows. In Section~\ref{sec:related}, we review the related work, and in Section~\ref{sec:setting}, we define the TGB generator. Section~\ref{sec:theory} presents the theory, Section~\ref{sec:exp} reports the experiments, and Section~\ref{sec:conclusion} concludes the paper.

\section{Related Work}\label{sec:related}
In this section, we review the related work in three categories.

\subsection{Sampled Softmax and Logit Correction}
Sampled training objectives have a long history in language modeling, where importance sampling was introduced for the softmax~\cite{bengio2008adaptive} and later scaled to large vocabularies~\cite{jean2015large}. The conditions under which noise-contrastive estimation and negative sampling are consistent for conditional models are also known~\cite{gutmann2010nce,ma2018nce}. To correct the effect of the sampler, the log of the sampling probability is subtracted from the score. This correction is used in recommendation, where in-batch negatives follow item popularity~\cite{yi2019sampling,yang2020mns}, and in classification, where logit adjustment applies it to label priors~\cite{menon2021logit}. For graphs, negative samplers have been derived from the data distribution~\cite{yang2023region,wang2026negsampling} or built into the forward pass of a graph neural network~\cite{wang2025efficientlp}. Recently, Yu and Ha gave the posterior of a list drawn without replacement for temporal link prediction~\cite{yu2026allentity}, and Zhang et al. related the optimal evaluation score to the trained one through the ratio of the two samplers~\cite{zhang2026blind}. However, these works treat the sampled list as given, and none of them examines a generator that fixes its counts per stratum, or what such a list reveals about its answer.

\subsection{Negatives for Temporal Link Prediction}
In temporal link prediction, historical negatives are used for both evaluation and training. For evaluation, historical and inductive negatives were proposed to make the task harder~\cite{poursafaei2022edgebank}. TGB fixed lists that mix historical and random destinations~\cite{huang2023tgb,gastinger2024tgb2}, whereas TGB-Seq uses uniform negatives on datasets with few repeated edges~\cite{yi2025tgbseq}. For training, ENS~\cite{gao2024ens} and CurNM~\cite{chen2024curnm} schedule historical negatives as a curriculum, and ATNSF combines them with a pairwise sampled softmax~\cite{jiang2026atnsf}. Several works also show that the lists reward particular scores. For instance, recency and popularity heuristics are competitive with neural models on TGB~\cite{cornell2025heuristics,daniluk2023global,dileo2024heuristics}, and a model that suppresses historical edges scores well on tgbl-review~\cite{cornell2025measuring}. Hence, ClockRace and StreamTab draw their training or context negatives in the way the evaluation draws them~\cite{keskivalkama2026clockrace,yang2026streamtab}. However, none of these methods corrects the logits by the sampling probability, and none investigates whether the lists of the benchmark carry information about the answer.

\subsection{Evaluation of Temporal Link Predictors}
Several studies have also examined the evaluation of temporal link predictors. Sampled ranking metrics can disagree with full ranking~\cite{krichene2020sampled,cornell2025measuring}, and the sampler changes model rankings~\cite{yu2026allentity}. To avoid sampling, exhaustive evaluation was proposed at a high cost~\cite{poursafaei2023exhaustive}, and BenchTemp unifies the metrics across datasets~\cite{huang2024benchtemp}. Besides the metric and the sampler, batch-based processing of the event stream can leak or hide events~\cite{lampert2026forecasting,chmura2025tgm}. More broadly, label leakage is a known source of inflated results in machine learning~\cite{kapoor2023leakage}, and it has been found in the node affinity task of TGB~\cite{wang2026pointintime}. Hence, what a sampled list rewards affects all model families that are compared on it. These include memory models and neighborhood encoders~\cite{rossi2020tgn,kumar2019jodie,xu2020tgat,wang2021cawn,yu2023dyglib}, walk-based and candidate-aware models~\cite{lu2024tpnet,yi2025craft,xu2026seqfilter}, recent propagation and point-process models~\cite{zheng2023tapgnn,zheng2024tipgnn,duan2024dycpm,liu2024mtgn,xu2025unidyg}, and count-based predictors~\cite{qarkaxhija2026smoothed,fei2026revisiting}, which are surveyed in~\cite{gravina2024dynamic,kazemi2020representation,longa2023temporal}. However, to the best of our knowledge, no existing work reports that the composition of a TGB list reveals whether the positive is a repeat, or measures whether a trained ranker learns to read it.

\section{Setting and the History-Mixed Generator}\label{sec:setting}
In this section, we define the queries and the TGB generator.

\subsection{Queries, Lists, and Targets}
A query $q=(u,v^+,t)$ asks for the destination of source $u$ at time $t$. Here, $D$ is the set of $N$ distinct destinations observed in the dataset, and $P_q$ is the set of true destinations of $u$ at $t$. The true distribution over destinations given the history is denoted by $\ps(x)=\Pr(v^+=x\mid u,t)$, and Table~\ref{tab:notation} lists the notation. For each query, the benchmark draws a list $C$, which consists of $v^+$ and $n$ negatives, and a predictor scores this list. The reciprocal rank is then computed by the TGB tie rule, in which ties count one half. Let $H_u$ be the set of destinations of $u$ in the training split, with $h=|H_u|$ and $h'=|H_u\setminus P_q|$. A positive is called a repeat when it lies in $H_u$. Most rankers in this paper are per-candidate, that is, their score of $x$ depends on $x$, $u$, $t$, and the history, but not on the other candidates of the list, whereas the list-aware rankers of Section~\ref{sec:gen} use these as well.

\begin{table}[!t]
\caption{Notation}\label{tab:notation}
\centering\footnotesize
\begin{tabular}{@{}p{0.2\columnwidth}p{0.73\columnwidth}@{}}
\toprule
Symbol & Meaning\\
\midrule
$q=(u,v^+,t)$ & query: source, positive destination, time\\
$D$, $N$ & destination set and its size\\
$P_q$ & true destinations of $u$ at time $t$\\
$H_u$, $h$, $h'$ & training destinations of $u$; $|H_u|$; $|H_u\setminus P_q|$\\
$C$, $n$ & candidate list; number of negatives\\
$\ps(x)$ & true probability that $x$ is the destination\\
$\pi(x)$ & probability that the generator includes $x$\\
$\pit(x)$ & declared target, given in \eqref{eq:pit}\\
$\qtr(x)$ & training proposal, $\frac{1-\lambda}{N}+\lambda\frac{\1[x\in H_u]}{h}$, $\lambda=\frac12$\\
$k$ & training negatives per positive (20)\\
$\kappa(C)$ & composition $|C\cap H_u|$\\
$\1[\cdot]$ & indicator function\\
U, H, HC & uniform, historical, corrected historical training\\
G, Gb & training on lists of the TGB or blind generator\\
\bottomrule
\end{tabular}
\end{table}

\subsection{The TGB Generator}
\begin{definition}[History-mixed generator]\label{def:gen}
For query $q$, the generator removes all positives $P_q$, draws $m=\min(n/2,h')$ negatives uniformly without replacement from $H_u\setminus P_q$, and draws $n-m$ negatives uniformly from $D\setminus(H_u\cup P_q)$. The query is in regime A when $h\le n/2$ and in regime B when $h>n/2$, and $n$ is even.
\end{definition}
In regime A, $h'\le h\le n/2$, and hence the list contains every historical destination other than the positives. For a query with one positive in regime B, $h'\ge n/2$, and the list contains exactly $n/2$ historical negatives. Definition~\ref{def:gen} follows the history-and-random strategy of the TGB negative generator~\cite{huang2023tgb}. This generator removes every positive of the source at time $t$ before drawing, and it takes $H_u$ from the training split. However, it draws its random negatives from the range of destination identifiers rather than from $D$, which has little effect on the MRR (Section~\ref{sec:tgbexp}).

\section{Theory}\label{sec:theory}
In this section, we present the target of a sampled list, the sampler offset, the composition leak, and the composition-blind generator in turn.

\subsection{The Target of a Sampled List}
\begin{proposition}[List posterior~\cite{yu2026allentity}]\label{prop:post}
Suppose each destination $x\neq v^+$ enters the list independently with probability $\pi(x)$. Then $\Pr(v^+=x\mid C)\propto \ps(x)/\pi(x)$ for $x\in C$, and ranking the list by $\ps(x)/\pi(x)$ maximizes the expected reciprocal rank.
\end{proposition}
\begin{proof}
Given $v^+=x$, the probability of the list is $\prod_{y\in C\setminus\{x\}}\pi(y)\prod_{y\notin C}(1-\pi(y))=Z(C)/\pi(x)$ with $Z(C)$ independent of $x$, and Bayes' rule gives the posterior. The expected reciprocal rank of an ordering is $\sum_i \Pr(\text{the item at rank } i \text{ is } v^+)/i$. Since $1/i$ decreases in $i$, the rearrangement inequality shows that sorting by the posterior maximizes the sum.
\end{proof}

\begin{example}
Let $D=\{a,b,c\}$, $\ps=(0.5,0.3,0.2)$, $\pi=(1,0.5,0.5)$, and $C=\{a,b\}$. Then $\Pr(C,v^+=a)=0.5\cdot0.5\cdot0.5=0.125$ ($b$ in, $c$ out) and $\Pr(C,v^+=b)=0.3\cdot1\cdot0.5=0.15$ ($a$ in, $c$ out). The posterior ratio is $1.2=(0.3/0.5)/(0.5/1)$, and hence $b$ ranks above $a$ although $\ps(a)>\ps(b)$.
\end{example}

Under the TGB generator, a historical destination is far more likely to be included than a new one. Hence, a ranker that scores each candidate on its own should demote historical destinations relative to $\ps$. However, TGB lists fix the number of historical negatives, and therefore their members are not included independently. To overcome this issue, we show in Proposition~\ref{prop:blind} that the same factorization holds exactly for a generator with fixed counts that hides the composition.

\subsection{The Sampler Offset}
\begin{lemma}[Sampler offset]\label{lem:offset}
Train scores $s(x)$ by the sampled softmax loss $-s(v^+)+\log\bigl(e^{s(v^+)}+\sum_{j=1}^{k}e^{s(x_j)}\bigr)$, $k\ge1$, with negatives $x_j$ drawn independently from $\qtr$, duplicates kept, where $\qtr(x)>0$ wherever $\ps(x)>0$. If the model class contains $\log\ps-\log\qtr$, the population minimizer satisfies $s(x)=\log\ps(x)-\log\qtr(x)+c$. If every logit, the positive's included, is replaced by $s(x)-\log\qtr(x)$, the minimizer satisfies $s(x)=\log\ps(x)+c$.
\end{lemma}
\begin{proof}
Shuffle the $k+1$ items into slots at random. The loss is the log-loss of predicting which slot holds the positive from the items $y_0,\dots,y_k$. Given the items, slot $i$ holds the positive with probability proportional to $\ps(y_i)\prod_{j\neq i}\qtr(y_j)$, that is, to $\ps(y_i)/\qtr(y_i)$. A softmax over the slots with $s=\log\ps-\log\qtr+c$ equals this posterior, and the posterior minimizes the expected log-loss among all predictors, which gives the minimizer for every $k$. The corrected loss is the same loss in the variable $s-\log\qtr$.
\end{proof}

The historical training condition H of Section~\ref{sec:exp} uses the proposal $\qtr(x)=\frac{1}{2N}+\frac{\1[x\in H_u]}{2h}$. For this proposal, the uncorrected optimum demotes a historical destination by $\log(1+N/h)$ relative to a new one. A per-candidate ranking of TGB lists should also demote historical destinations (Proposition~\ref{prop:post}), but by a different amount, and Section~\ref{sec:blind} compares the two demotions.

\subsection{The Composition Leak}
\begin{proposition}[Composition]\label{prop:comp}
Under Definition~\ref{def:gen}, let the query satisfy $h'\ge n/2$, which holds in regime B for every query with one positive. Then $\kappa(C)=|C\cap H_u|=n/2+\1[v^+\in H_u]$, and for a query with one positive in regime B, the list posterior is proportional to $\ps(x)\1[x\in H_u]$ if $\kappa=n/2+1$ and to $\ps(x)\1[x\notin H_u]$ if $\kappa=n/2$. For a query with one positive in regime A, $\kappa(C)=h$ whether or not $v^+\in H_u$.
\end{proposition}
\begin{proof}
If $h'\ge n/2$, the generator adds $n/2$ historical negatives, and since every other positive is removed, the positive adds one more historical candidate exactly when $v^+\in H_u$. For one positive in regime B, $h'\ge n/2$ holds whatever the positive is, and the value of $\kappa$ therefore fixes its group. Within that group, every candidate gives the list the same probability, and hence the posterior is proportional to $\ps$. In regime A with one positive, the generator adds all $h'=h-\1[v^+\in H_u]$ historical destinations other than the positive, and hence $\kappa=h'+\1[v^+\in H_u]=h$.
\end{proof}

\begin{corollary}[Probe]\label{cor:probe}
A ranker that reads only $\kappa(C)$ and $H_u$ gives one score to the historical candidates and another to the new ones, ranking the historical group first if $\kappa=n/2+1$ and the new group first otherwise. Under the TGB tie rule, its reciprocal rank on every query with $h'\ge n/2$ is $4/(n+4)$, whereas a constant score gives $2/(n+2)$.
\end{corollary}
\begin{proof}
The positive lies in the first group, which has $n/2+1$ members in both cases. With the TGB tie rule, all members of a tied group of size $g$ share rank $(g+1)/2$, and the reciprocal rank is $2/(n/2+2)=4/(n+4)$. A constant score ties all $n+1$ candidates, giving $2/(n+2)$.
\end{proof}

The boundary case $h=n/2$ belongs to regime A, where $\kappa=n/2$ for repeat and new positives alike, and hence nothing is revealed. Since the TGB generator removes every positive of the source at time $t$ before drawing, $\kappa$ never counts the other positives of a query. Hence, the leak reaches every regime-B query with $h'\ge n/2$, whatever its number of positives. However, reading $\kappa$ requires the whole list, and hence a per-candidate ranker, which orders any two candidates in the same way in every list, cannot use the leak. In contrast, a model that scores the list jointly, or uses list-level statistics, can combine the leak with real evidence. In Section~\ref{sec:gen}, we measure whether a trained list-aware ranker learns to do so.

\subsection{A Composition-Blind Generator}\label{sec:blind}
The leak arises because the TGB generator fixes the number of historical negatives. To remove it, we propose a generator that fixes the number of historical candidates instead, with the positive included, and hence the count no longer depends on the positive. In Fig.~\ref{fig:gen}(a), every list then holds two historical candidates.
\begin{proposition}[Blind generator]\label{prop:blind}
For a query with one positive, let $a=\min(n/2,h)$. Draw $m^\circ=a-\1[v^+\in H_u]$ negatives uniformly from $H_u\setminus\{v^+\}$ and $n-m^\circ$ uniformly from $D\setminus(H_u\cup\{v^+\})$. Then (i) $\kappa(C)=a$ for every query, a function of the history of $u$ alone; and (ii) for every list $C$ that the generator can produce and $x\in C$, $\Pr(C\mid v^+=x)\propto 1/\pit(x)$ with
\begin{equation}
\pit(x)=\begin{cases}a/h, & x\in H_u,\\ (n-a+1)/(N-h), & x\notin H_u.\end{cases}\label{eq:pit}
\end{equation}
\end{proposition}
\begin{proof}
(i) The list holds $m^\circ+\1[v^+\in H_u]=a$ historical candidates. (ii) If $x\in H_u$, the list fixes $a-1$ other historical and $n-a+1$ new candidates, with probability $\binom{h-1}{a-1}^{-1}\binom{N-h}{n-a+1}^{-1}$. If $x\notin H_u$, it fixes $a$ historical and $n-a$ other new candidates, with probability $\binom{h}{a}^{-1}\binom{N-h-1}{n-a}^{-1}$. Using $\binom{h}{a}/\binom{h-1}{a-1}=h/a$ and $\binom{N-h-1}{n-a}/\binom{N-h}{n-a+1}=(n-a+1)/(N-h)$, the ratio of the first probability to the second is $\frac{h}{a}\cdot\frac{n-a+1}{N-h}=\pit(x\notin H_u)/\pit(x\in H_u)$.
\end{proof}

From (ii) and the argument of Proposition~\ref{prop:post}, the posterior of a blind list is $\Pr(v^+=x\mid C)\propto\ps(x)/\pit(x)$ for every $x\in C$, which is a per-candidate score. Hence, on blind lists, no ranker that reads the whole list can rank better than a per-candidate ranker that scores each candidate by $\ps/\pit$. This target also allows us to compare the offset of uncorrected training with the demotion that a history-mixed list rewards.

\begin{corollary}[Offset and declared target]\label{cor:gap}
For the target $\pit$ of \eqref{eq:pit}, the uncorrected optimum of condition H ranks every list as $\ps/\pit$ does, whatever $\ps$ is, if and only if $\log(1+N/h)=\log\bigl(\pit(\text{hist})/\pit(\text{new})\bigr)$. In regime A, the difference is $\log\frac{N+h}{h}-\log\frac{N-h}{n-h+1}$, and in regime B, it is $\log\frac{N+h}{N-h}+\log\frac{n+2}{n}$.
\end{corollary}
\begin{proof}
Both rankings are $\ps$ times a factor that takes one value on historical and one on new candidates, and they agree on every list for every $\ps$ exactly when the two ratios of factors agree. With $a=h$ in regime A and $a=n/2$ in regime B, \eqref{eq:pit} gives $\pit(\text{hist})/\pit(\text{new})=\frac{a(N-h)}{h(n-a+1)}$, and the offset gives $\frac{N+h}{h}$.
\end{proof}
For $N=10^5$ and $n=20$, the regime-A difference is 3.00, 2.25, 1.16, and 0.10 nats at $h=1$, 2, 5, and 10, respectively, whereas the regime-B difference is about $\log1.1=0.10$. Hence, uncorrected training fits this target well for sources with long histories, but poorly for sources with one or two past destinations. However, in regime B, the shipped lists also carry their composition, which this target ignores. The argument behind this target also holds beyond the two strata of TGB, as shown next.

\begin{proposition}[Fixed-count strata]\label{prop:strata}
Partition $D$ into strata $S_1,\dots,S_J$ and fix counts $a_j\ge1$ with $\sum_j a_j=n+1$ and $a_j\le|S_j|$. For a query with one positive $v^+\in S_k$, draw $a_k-1$ negatives uniformly from $S_k\setminus\{v^+\}$ and $a_j$ from every other $S_j$. Then every list holds $a_j$ members of each $S_j$ whatever $v^+$ is, and $\Pr(C\mid v^+=x)\propto|S_j|/a_j$ for $x\in C\cap S_j$.
\end{proposition}
\begin{proof}
Given $v^+=x\in S_j$, a list with these counts has probability $\binom{|S_j|-1}{a_j-1}^{-1}\prod_{i\neq j}\binom{|S_i|}{a_i}^{-1}=\frac{|S_j|}{a_j}\prod_{i}\binom{|S_i|}{a_i}^{-1}$, because $\binom{M-1}{a-1}=\frac{a}{M}\binom{M}{a}$, and the product does not depend on $x$.
\end{proof}
Proposition~\ref{prop:blind}(ii) is the case of two strata, namely $H_u$ with $a$ members and $D\setminus H_u$ with $n-a+1$ members. The posterior $\ps(x)\,|S_j|/a_j$ is an instance of the without-replacement posterior of Yu and Ha~\cite{yu2026allentity}. Hence, any generator that fixes the number of negatives per stratum can be made composition-blind by fixing the number of candidates instead. When $h\le n/2$, the TGB and blind generators coincide for a query with one positive, and only the regime-B lists change.
\begin{corollary}[Training on fixed-count lists]\label{cor:train}
Suppose the $n$ negatives of each training query are drawn by the generator of Proposition~\ref{prop:blind}, and scores are trained by the softmax loss over the $n+1$ candidates. If the model class contains $\log\ps-\log\pit$, the population minimizer satisfies $s(x)=\log\ps(x)-\log\pit(x)+c$.
\end{corollary}
\begin{proof}
Shuffle the candidates into slots at random, as in the proof of Lemma~\ref{lem:offset}. Given the set of candidates, slot $i$ holds the positive with probability proportional to $\ps(y_i)\Pr(C\mid v^+=y_i)$, which is proportional to $\ps(y_i)/\pit(y_i)$ by Proposition~\ref{prop:blind}(ii). The softmax with $s=\log\ps-\log\pit+c$ equals this posterior, and the posterior minimizes the expected log-loss.
\end{proof}
In contrast, under the TGB generator, the posterior of a regime-B list also depends on $\kappa(C)$ (Proposition~\ref{prop:comp}). Hence, a model that reads the whole list can lower the training loss further by reading $\kappa$, which is the shortcut tested in Section~\ref{sec:gen}. However, for a query in regime A with one positive, $\kappa=h$ carries no such information, and the two posteriors coincide.

\begin{definition}[Declared target]\label{def:declared}
A benchmark is said to declare the target $\pit$ of \eqref{eq:pit} when it ships history-mixed lists together with this target. A model that estimates $\log\ps$ up to a constant is evaluated on these lists by the declared score $s(x)-\log\pit(x)$. The resulting MRR is called the declared MRR, and the MRR of $s$ itself is called the raw MRR.
\end{definition}

From Propositions~\ref{prop:post} and~\ref{prop:blind}, the declared MRR of a perfect model is the best MRR attainable on blind lists. On the shipped lists, \eqref{eq:pit} is exact in regime A for queries with one positive. However, in regime B, the shipped lists are not blind, and \eqref{eq:pit} is then the target of the blind generator that would replace them. The declared target leaves the benchmark files unchanged, and it is meant for a model trained for $\ps$. In contrast, a model trained with uncorrected historical negatives already carries an offset, and hence it should be scored raw. Definition~\ref{def:declared} is a post-hoc logit adjustment~\cite{menon2021logit} with the inclusion probability in place of a label prior, and it assumes that $s$ is a calibrated log-probability. Since a submitter can undo it, the declared target is a reporting convention rather than an enforceable metric.

\section{Experiments}\label{sec:exp}
In this section, we test the theory on the shipped TGB files, on synthetic lists, and with trained rankers on 12 datasets.

\subsection{Audit of the Shipped Lists}\label{sec:audit}
To audit the shipped lists, we read the test files of four TGB datasets and checked every query against Definition~\ref{def:gen}, with $H_u$ taken from the training split. These files are distributed by the py-tgb loader, in their second version for tgbl-review and tgbl-coin. From Table~\ref{tab:audit}, it can be observed that every query of all four files matches the definition. The identity $\kappa(C)=\min(n/2,h')+\1[v^+\in H_u]$ also holds on every query, including the 58.6\%, 21.4\%, and 96.3\% of queries with several positives on tgbl-review, tgbl-coin, and tgbl-flight, respectively. In regime B with one positive, the composition probe of Corollary~\ref{cor:probe} reaches exactly the predicted MRR on every dataset. This agreement follows from the identity, and hence it is not an independent test of the proposition. The shipped lists also confirm how the random negatives are drawn. For this, we compared the share of them that never occur as destinations with the expectation for uniform draws over the range of destination identifiers. The two match, with 15.32\% against 15.32\% on tgbl-review and 18.62\% against 18.61\% on tgbl-comment. The observed and range sizes $N$ are 298{,}590 and 352{,}622 on tgbl-review, 628{,}373 and 638{,}486 on tgbl-coin, and 809{,}700 and 994{,}790 on tgbl-comment.

\begin{table*}[!t]
\caption{Audit of the shipped TGB test lists}\label{tab:audit}
\centering\footnotesize
\begin{tabular}{@{}lrrrrrrrr@{}}
\toprule
Dataset & $n$ & Test queries & Match (\%) & Several (\%) & Regime B (\%) & Probe MRR & $4/(n+4)$ & Constant\\
\midrule
tgbl-review & 100 & 728{,}919 & 100.0 & 58.60 & 0.90 & 3.85 & 3.85 & 1.96 \\
tgbl-comment & 20 & 6{,}647{,}176 & 100.0 & 0.00 & 61.42 & 16.67 & 16.67 & 9.09 \\
tgbl-coin & 20 & 3{,}421{,}411 & 100.0 & 21.38 & 42.80 & 16.67 & 16.67 & 9.09 \\
tgbl-flight & 20 & 10{,}026{,}943 & 100.0 & 96.28 & 3.42 & 16.67 & 16.67 & 9.09 \\
 
\bottomrule
\end{tabular}\\[2pt]
\parbox{0.92\textwidth}{\footnotesize Match: queries that follow Definition~\ref{def:gen}. Several: queries with more than one positive (\%). Regime B: single-positive queries in regime B (\%). Probe: MRR of the composition probe on those queries; Constant: MRR of a constant score.}
\end{table*}

The size of the leak depends on how many queries fall in regime B and on how informative the composition is there. Regime B holds 61.4\% of the test queries of tgbl-comment, 60.8\% of tgbl-coin, and 99.1\% of tgbl-flight, but only 1.8\% of tgbl-review, where regime B needs more than 50 historical destinations. These shares cover all queries, whereas Table~\ref{tab:audit} counts only those with one positive. Over all test queries, the mutual information between $\kappa$ and the repeat indicator, given $h$, is 0.485 bits on tgbl-coin, 0.227 on tgbl-flight, 0.178 on tgbl-comment, and 0.0007 on tgbl-review. A rule that ignores the composition can also always rank the historical group first or always the new group first. Over the regime-B queries, the probe exceeds the better of these two fixed orders by 3.42 points on tgbl-coin, where repeats and new positives are both common. However, the margin is only 0.60 on tgbl-comment, 0.47 on tgbl-flight, and 0.005 on tgbl-review. This is because one group holds almost all positives on these datasets, and a fixed order is already close to the probe.

\subsection{A Perfect Model on Synthetic Lists}
\begin{figure*}[!t]
\centering
\includegraphics[width=\textwidth]{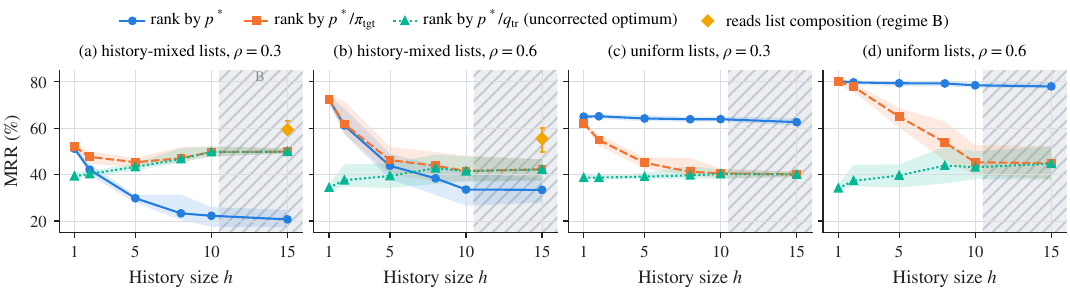}
\caption{A perfect model on synthetic lists ($N=2000$, $n=20$), where shading marks regime B and bands give the range over ten draws of $\ps$.}\label{fig:sim}
\end{figure*}

To separate the target from the model error, we ranked synthetic lists with the true distribution, using $N=2000$ destinations, $n=20$, and histories of $h\in\{1,2,5,8,10,15\}$ destinations that hold probability mass $\rho\in\{0.3,0.6\}$. The distribution $\ps$ is a Dirichlet draw with concentration 1 on the history and 0.3 elsewhere, and each setting averages ten draws of 4{,}000 queries. In Fig.~\ref{fig:sim}, we compare four rankings, namely by $\ps$, by $\ps/\pit$, by the uncorrected optimum $\ps/\qtr$ of Lemma~\ref{lem:offset}, and, in regime B, by $\ps$ after reading the composition. These simulations use $(n/2)/(N-h)$ instead of $(n/2+1)/(N-h)$ for new candidates in regime B, which changes their MRR by at most 0.21 points from the exact \eqref{eq:pit}.

From Fig.~\ref{fig:sim}, it can be observed that ranking by $\ps$ is far from optimal on history-mixed lists. At $h=15$ and $\rho=0.3$, it reaches less than half the MRR of $\ps/\pit$ (20.75 against 49.92). As predicted by Corollary~\ref{cor:gap}, the uncorrected optimum remains within 0.1 points of $\ps/\pit$ for $h\ge 10$, but it falls well below for short histories. In regime B, reading the composition adds a further 9.5 and 13.3 points. To compare shipped and blind lists, we ran a second simulation at $h=15$ with its own draws of $\ps$. There, the ranking by $\ps/\pit$ keeps its MRR on blind lists, with 49.32 and 42.43 for $\rho=0.3$ and $0.6$, respectively, against 49.80 and 42.31 on shipped lists. In contrast, the ranking that reads the composition falls from 59.29 and 55.49 to 46.79 and 29.71, below the declared ranking. On uniform lists, ranking by $\ps$ is the best, and the uncorrected optimum loses 22.6 to 46.2 points. Hence, a uniform benchmark always penalizes the offset of uncorrected training, whereas history-mixed lists reward it for long histories and penalize it for very short ones ($h\le2$, and $h=5$ at $\rho=0.6$).

\subsection{Setup of the Trained Rankers}\label{sec:setup}
We evaluated the trained rankers on 12 public datasets with 0.16 to 44.3 million events. Out of these, the eight TGB-Seq datasets~\cite{yi2025tgbseq}, listed in Table~\ref{tab:seq}, come with uniform test lists. Only Taobao and Yelp among them have test pairs that occurred earlier in the stream (18.7\% and 8.0\%), and on Taobao, 7.5\% of the test pairs are repeats with respect to the training split. The remaining four are the TGB datasets~\cite{huang2023tgb} tgbl-wiki, tgbl-review, tgbl-coin, and tgbl-comment, of which the last three have history-mixed lists. Since the lists of tgbl-wiki hold all destinations and have no composition to audit, tgbl-flight takes its place in the audit of Section~\ref{sec:audit}.

On these datasets, we first trained three model families under three conditions. In condition U, $k=20$ uniform negatives are drawn for each positive. In condition H, each negative is drawn from the history of $u$ with probability $\lambda=\frac12$ (when $u$ has history) and uniformly otherwise. Condition HC (H, corrected) uses the same draws as H, but it subtracts $\log\qtr(x)$ from every logit. During training, the history of the count rankers is the set $\tilde H_u$ of the destinations of $u$ before the start of the current chunk. All conditions keep duplicate negatives and minimize the sampled softmax with the positive in the denominator.

The log-linear and MLP rankers take as input 16 per-candidate count statistics (destination activity, pair and transition counts, two- and three-step path counts, and ages). They also take one interaction input, $\1[\text{pair seen}]\cdot\log(1+h)$, but no plain seen-pair indicator. The MLP can approximate this indicator from the pair count, whereas the log-linear ranker cannot. On the last 200{,}000 training queries, we fitted the log-linear model by the limited-memory BFGS method (L-BFGS) with $L_2$ penalty $10^{-4}$, and we trained the MLP (17-64-64-1, ReLU) by Adam with a learning rate of $10^{-3}$ for 10 epochs. The count statistics of both rankers are computed under a chunk rule, that is, from the events before the start of a chunk of 250{,}000 events (5{,}000 on tgbl-wiki). On Patent, the history-only rows of the release are kept as visible events, which are never used as training queries.

We re-implemented DyGFormer~\cite{yu2023dyglib} in PyTorch and verified it layer by layer against the DyGLib code. As in DyGLib, this model reads the events strictly before the query time. Its configuration uses sequences of length 32, that is, the node and its 31 most recent neighbors, patch size 1, two Transformer layers with two heads, channel dimension 50, dropout 0.1, Adam with a learning rate of $10^{-4}$, batches of 200 queries, and five epochs on the last $10^6$ training events. To let the three conditions share one objective, we replaced the binary loss of DyGLib with the sampled softmax, and we used no node or edge features. To bound the run time, we scored every second test query of tgbl-comment. On Taobao, seed 0 scored every fourth test query, whereas seeds 1 and 2 scored all of them.

Two further conditions were trained on whole lists for the three TGB datasets with history-mixed lists. In condition G, we drew the $n$ negatives of each training query by the TGB generator, with $\tilde H_u$ in place of $H_u$. In condition Gb, we drew them by the blind generator from the same history. The log-linear and MLP rankers also receive an indicator, which tells whether the candidate lies in the history set of the generator. These rankers (G, G-MLP, Gb, Gb-MLP) are trained by the softmax over the list without correction. Further, we trained a list-aware ranker, called Set, in the same way but for 20 epochs (G-Set, Gb-Set). This ranker is a DeepSets model~\cite{zaheer2017deepsets}, in which each candidate is passed through two layers of width 64 and the list is pooled by the mean. Each candidate is then scored from its own embedding, the mean, and their product, and hence the model can read $\kappa$.

To cover queries with several positives, we ran the blind generator with $a=\min(n/2,h')$ for both the training and the test lists, with the positive included in the count. In regime B with one positive, this rule coincides with Proposition~\ref{prop:blind}, and with several positives, a list holds the same $a$ whichever is scored. However, in regime A, $h'$ leaves out the positives, and hence $a$ depends on whether the positive lies in the history. Such lists are not blind, and we therefore compare shipped and blind lists only in regime B, where the blind lists hold $\kappa=n/2$ on at least 99.8\% of the queries per dataset. Corollary~\ref{cor:train} likewise applies to the regime-B queries with one positive.

We ran the count rankers with seeds 0--2 on YouTube and the four TGB datasets, and DyGFormer with seeds 0--2 on the four TGB datasets, YouTube, and Taobao. All other cells use seed 0, and for these cells, the main paired differences in the text carry 95\% intervals over source clusters. All runs used one NVIDIA A100 GPU, on which one run of the count rankers, which trains both rankers under the three conditions and scores all lists, took between 0.8 and 138.0 minutes, whereas one DyGFormer run took between 23 and 349 minutes. The code and the result files will be released with the paper.

To verify our re-implementation, we compared the raw MRR of the uniform-trained DyGFormer on the shipped test lists with the published DyGLib results~\cite{yi2025tgbseq,huang2023tgb}. This MRR is within 3.8 points of the published value on eight of the nine datasets with a published number. For instance, we obtained 53.31 against 49.58 on Flickr, 12.95 against 14.20 on Patent, and 75.38 against 75.17 on tgbl-coin. However, it is lower on tgbl-review (17.00 against 22.40), and since the cause of this gap has not been identified, the DyGFormer results on this dataset should be read with care.

\subsection{Results on Uniform Lists}
\begin{figure*}[!t]
\centering
\includegraphics[width=\textwidth]{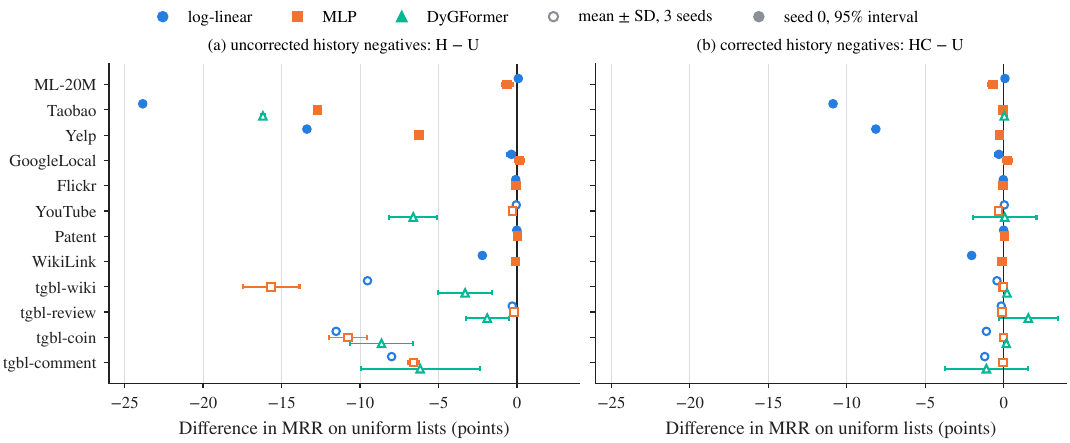}
\caption{Change in MRR on uniform lists caused by historical training negatives, without and with the correction; filled markers give seed 0 with 95\% intervals over source clusters, and open markers the mean $\pm$ SD over three seeds.}\label{fig:uniform}
\end{figure*}

Fig.~\ref{fig:uniform} and Table~\ref{tab:seq} report the effect of the sampler on newly drawn uniform lists for every tenth test query, where $\ps$ is the right target. It can be observed that uncorrected historical negatives reduce the MRR on every dataset with repeated pairs. The largest loss occurs on Taobao, where the log-linear ranker loses 23.84 points ([$-$24.02, $-$23.66] for H$-$U). On the six TGB-Seq datasets without repeated pairs, historical candidates are never positives, and demoting them changes the MRR of the count rankers by at most 0.63 points, except for the log-linear ranker on WikiLink ($-$2.21 [$-$2.26, $-$2.16]). DyGFormer, however, loses 6.61 points on YouTube (mean of three seeds), although this dataset has no repeated pairs. This loss is due to the uncorrected offset, because HC draws the same negatives and returns to the MRR of U (48.61 against 48.54). The offset may reach new candidates because DyGFormer encodes neighbor co-occurrence, which past destinations share with candidates that have similar neighbors.

\begin{table*}[!t]
\caption{TGB-Seq test MRR (\%) against 100 uniform negatives}\label{tab:seq}
\centering\footnotesize
\begin{tabular}{@{}lrrrrrrrrr@{}}
\toprule
& \multicolumn{3}{c}{Log-linear} & \multicolumn{3}{c}{MLP} & \multicolumn{3}{c}{DyGFormer}\\
\cmidrule(lr){2-4}\cmidrule(lr){5-7}\cmidrule(lr){8-10}
Dataset & U & H & HC & U & H & HC & U & H & HC\\
\midrule
ML-20M & 29.95 & \textbf{30.03} & \textbf{30.03} & \textbf{32.47} & 31.84 & 31.77 & -- & -- & -- \\
Taobao & \textbf{54.87} & 31.02 & 43.99 & \textbf{56.32} & 43.61 & 56.29 & 40.54$\pm$0.30 & 24.35$\pm$0.18 & \textbf{40.57}$\pm$0.14 \\
Yelp & \textbf{65.64} & 52.25 & 57.49 & \textbf{68.44} & 62.19 & 68.18 & \textbf{20.98} & -- & -- \\
GoogleLocal & \textbf{49.98} & 49.62 & 49.68 & 50.78 & 50.93 & \textbf{51.03} & \textbf{17.23} & -- & -- \\
Flickr & \textbf{67.25} & 67.17 & 67.22 & \textbf{72.58} & 72.52 & 72.54 & \textbf{53.16} & -- & -- \\
YouTube & 63.18$\pm$0.04 & 63.13$\pm$0.02 & \textbf{63.21}$\pm$0.01 & \textbf{64.06}$\pm$0.14 & 63.76$\pm$0.17 & 63.72$\pm$0.19 & 48.54$\pm$1.15 & 41.93$\pm$1.10 & \textbf{48.61}$\pm$0.88 \\
Patent & \textbf{17.51} & 17.50 & \textbf{17.51} & 18.42 & 18.44 & \textbf{18.47} & \textbf{12.98} & -- & -- \\
WikiLink & \textbf{81.10} & 78.89 & 79.06 & \textbf{83.29} & 83.20 & 83.17 & -- & -- & -- \\
 
\bottomrule
\end{tabular}\\[2pt]
\parbox{0.92\textwidth}{\footnotesize Differences in the text are computed before rounding. Seed 0, and mean $\pm$ SD of three seeds on YouTube and for DyGFormer on Taobao. DyGFormer was not run on ML-20M and WikiLink, and its H and HC were run on Taobao and YouTube only. Bold: the best of U, H, and HC for each family.}
\end{table*}

On uniform lists, the correction works as predicted by Lemma~\ref{lem:offset} for the flexible models. For the MLP, HC remains within 0.70 points of U on every dataset, and DyGFormer with HC is close to or above U wherever it was run. However, the log-linear ranker recovers only in part, since its HC still trails U by up to 10.87 points on Taobao ([$-$10.99, $-$10.76]), and on WikiLink, it regains little of the loss of H. This is because the lemma assumes a model class that contains the target of the loss, whereas a linear score over 17 inputs without a seen-pair indicator contains neither $\log\ps$ nor the offset $\log(1+N/h)$. Hence, the corrected and uniform losses have different optima within this misspecified class.

\subsection{Where the Offset Acts}\label{sec:mech}
To further investigate where the offset acts, we split the raw MRR of seed 0 by whether the positive is a repeat (Table~\ref{tab:mech}). Uncorrected historical negatives demote every historical candidate, whether it is the positive or a negative. As a result, the repeat MRR of both count rankers on Taobao falls from above 99 to below 6. The correction restores this MRR to above 99, and hence the remaining loss of the corrected log-linear ranker lies on the new positives (39.55 against 51.37 for U). On tgbl-review and tgbl-comment, the lists mix in historical negatives while few positives are repeats. Hence, the same demotion improves the new-pair MRR of the log-linear ranker by about 22 and 35 points, respectively. In contrast, on tgbl-wiki, where 61\% of positives are repeats, it lowers the repeat MRR. On tgbl-coin, the repeat MRR barely changes and the new-pair MRR rises. This may be because a repeat positive competes mostly with other historical candidates, which the offset demotes as much as the positive. However, the new-pair MRR also falls on Taobao and tgbl-wiki, and hence H training also changes the order among new candidates.

\begin{table}[!t]
\caption{Raw MRR (\%) on the shipped lists for repeat and new positives}\label{tab:mech}
\centering\footnotesize
\setlength{\tabcolsep}{2.4pt}
\begin{tabular}{@{}llrrrrrrr@{}}
\toprule
& & & \multicolumn{3}{c}{Repeat} & \multicolumn{3}{c}{New}\\
\cmidrule(lr){4-6}\cmidrule(lr){7-9}
Dataset & Family & Rep. & U & H & HC & U & H & HC\\
\midrule
Taobao & log-linear & 7.46 & 99.21 & 5.60 & 99.91 & 51.37 & 33.23 & 39.55 \\
 & MLP & 7.46 & 99.85 & 3.57 & 99.81 & 52.84 & 46.94 & 52.79 \\
\addlinespace[2pt]
tgbl-wiki & log-linear & 60.62 & 82.36 & 67.67 & 84.97 & 38.40 & 31.92 & 39.13 \\
 & MLP & 60.62 & 84.39 & 45.94 & 85.10 & 40.71 & 28.45 & 40.86 \\
\addlinespace[2pt]
tgbl-review & log-linear & 0.05 & 57.43 & 1.17 & 49.12 & 29.89 & 52.01 & 42.35 \\
 & MLP & 0.05 & 54.21 & 1.16 & 57.97 & 23.03 & 52.91 & 33.11 \\
\addlinespace[2pt]
tgbl-coin & log-linear & 57.87 & 82.87 & 82.15 & 85.37 & 64.23 & 65.64 & 63.21 \\
 & MLP & 57.87 & 84.64 & 84.78 & 86.44 & 66.58 & 74.79 & 66.09 \\
\addlinespace[2pt]
tgbl-comment & log-linear & 3.72 & 73.92 & 49.59 & 74.28 & 38.80 & 73.61 & 40.30 \\
 & MLP & 3.72 & 78.04 & 60.82 & 78.51 & 43.64 & 77.43 & 41.84 \\
 
\bottomrule
\end{tabular}\\[2pt]
\parbox{\columnwidth}{\footnotesize Seed 0. Rep.: share of repeat queries (\%).}
\end{table}

\begin{table*}[!t]
\caption{TGB test MRR (\%) under three evaluations}\label{tab:tgb}
\centering\footnotesize
\setlength{\tabcolsep}{3pt}
\begin{tabular}{@{}llrrrrrrrrr@{}}
\toprule
& & \multicolumn{3}{c}{Uniform lists} & \multicolumn{3}{c}{Shipped, raw} & \multicolumn{3}{c}{Shipped, declared}\\
\cmidrule(lr){3-5}\cmidrule(lr){6-8}\cmidrule(lr){9-11}
Dataset & Family & U & H & HC & U & H & HC & U & H & HC\\
\midrule
tgbl-review & log-linear & \textbf{48.95}$\pm$0.02 & 48.65$\pm$0.00 & 48.80$\pm$0.01 & 29.22$\pm$0.78 & \textbf{51.98}$\pm$0.01 & 42.38$\pm$0.07 & 51.53$\pm$0.23 & 51.98$\pm$0.01 & \textbf{52.10}$\pm$0.01 \\
tgbl-review & MLP & \textbf{49.78}$\pm$0.01 & 49.59$\pm$0.02 & 49.68$\pm$0.01 & 28.49$\pm$5.05 & \textbf{52.85}$\pm$0.04 & 35.17$\pm$2.84 & 52.74$\pm$0.17 & 52.85$\pm$0.04 & \textbf{52.93}$\pm$0.01 \\
tgbl-review & DyGFormer & 18.52$\pm$0.83 & 16.62$\pm$0.60 & \textbf{20.08}$\pm$2.69 & 17.00$\pm$0.68 & \textbf{18.36}$\pm$0.59 & 15.09$\pm$1.40 & 22.00$\pm$0.78 & 20.00$\pm$0.62 & \textbf{23.63}$\pm$2.71 \\
\midrule
tgbl-comment & log-linear & \textbf{49.29}$\pm$0.01 & 41.30$\pm$0.02 & 48.08$\pm$0.01 & 40.11$\pm$0.08 & \textbf{72.72}$\pm$0.01 & 41.51$\pm$0.05 & 75.84$\pm$0.03 & 72.49$\pm$0.01 & \textbf{77.14}$\pm$0.01 \\
tgbl-comment & MLP & \textbf{53.21}$\pm$0.02 & 46.60$\pm$0.36 & 53.16$\pm$0.09 & 43.35$\pm$1.38 & \textbf{76.75}$\pm$0.06 & 42.97$\pm$0.32 & 79.23$\pm$0.35 & 75.92$\pm$0.22 & \textbf{79.76}$\pm$0.02 \\
tgbl-comment & DyGFormer & \textbf{67.01}$\pm$2.58 & 60.84$\pm$1.73 & 65.90$\pm$0.47 & \textbf{68.86}$\pm$2.10 & 68.64$\pm$1.23 & 68.60$\pm$0.38 & \textbf{83.01}$\pm$1.89 & 78.53$\pm$0.91 & 82.41$\pm$0.23 \\
\midrule
tgbl-coin & log-linear & \textbf{87.68}$\pm$0.01 & 76.16$\pm$0.02 & 86.58$\pm$0.00 & 75.00$\pm$0.02 & 75.19$\pm$0.01 & \textbf{76.03}$\pm$0.01 & 80.24$\pm$0.01 & 55.89$\pm$0.05 & \textbf{81.99}$\pm$0.00 \\
tgbl-coin & MLP & \textbf{88.53}$\pm$0.06 & 77.75$\pm$1.16 & 88.51$\pm$0.04 & 77.18$\pm$0.13 & \textbf{80.44}$\pm$0.21 & 77.90$\pm$0.03 & 83.91$\pm$0.27 & 57.92$\pm$1.02 & \textbf{85.22}$\pm$0.06 \\
tgbl-coin & DyGFormer & 86.77$\pm$0.07 & 78.14$\pm$1.96 & \textbf{86.93}$\pm$0.05 & 75.38$\pm$0.15 & 75.79$\pm$0.73 & \textbf{76.54}$\pm$0.12 & 80.73$\pm$1.01 & 54.54$\pm$1.01 & \textbf{83.08}$\pm$0.06 \\
\midrule
tgbl-wiki & log-linear & \textbf{78.63}$\pm$0.03 & 69.10$\pm$0.02 & 78.20$\pm$0.01 & 65.08$\pm$0.05 & 53.54$\pm$0.05 & \textbf{66.92}$\pm$0.01 & 65.08$\pm$0.05 & 53.54$\pm$0.05 & \textbf{66.92}$\pm$0.01 \\
tgbl-wiki & MLP & \textbf{79.66}$\pm$0.11 & 64.00$\pm$1.87 & 79.63$\pm$0.12 & 67.05$\pm$0.17 & 41.66$\pm$2.97 & \textbf{67.67}$\pm$0.16 & 67.05$\pm$0.17 & 41.66$\pm$2.97 & \textbf{67.67}$\pm$0.16 \\
tgbl-wiki & DyGFormer & 88.88$\pm$0.06 & 85.58$\pm$1.69 & \textbf{89.09}$\pm$0.10 & 80.66$\pm$0.20 & 76.02$\pm$1.25 & \textbf{81.90}$\pm$0.09 & 80.66$\pm$0.20 & 76.02$\pm$1.25 & \textbf{81.90}$\pm$0.09 \\
 
\bottomrule
\end{tabular}\\[2pt]
\parbox{0.92\textwidth}{\footnotesize Mean $\pm$ SD over three seeds. Bold: the best of U, H, and HC in each evaluation. Declared: $s-\log\pit$ with $N$ the number of observed destinations; DyGFormer uses $(n/2)/(N-h)$ for new candidates in regime B.}
\end{table*}

\begin{table*}[!t]
\caption{Shipped TGB lists split by regime: test MRR (\%), mean over seeds 0--2}\label{tab:regime}
\centering\footnotesize
\setlength{\tabcolsep}{3pt}
\begin{tabular}{@{}llrrrrrrrrrrrrr@{}}
\toprule
& & & \multicolumn{4}{c}{Log-linear} & \multicolumn{4}{c}{MLP} & \multicolumn{4}{c}{DyGFormer}\\
\cmidrule(lr){4-7}\cmidrule(lr){8-11}\cmidrule(lr){12-15}
Dataset & Regime & Share & U & H & HC & U decl. & U & H & HC & U decl. & U & H & HC & U decl.\\
\midrule
tgbl-review & A & 98.2 & 29.34 & 51.87 & 42.40 & 51.41 & 28.67 & 52.73 & 35.22 & 52.63 & 17.14 & 18.53 & 15.24 & 21.84 \\
 & B & 1.8 & 22.81 & 58.14 & 41.35 & 58.31 & 18.95 & 59.63 & 32.56 & 58.82 & 9.17 & 8.66 & 6.95 & 31.19 \\
\addlinespace[2pt]
tgbl-coin & A & 39.2 & 82.39 & 78.18 & 82.10 & 85.52 & 84.26 & 87.07 & 85.09 & 89.32 & 85.13 & 82.95 & 86.06 & 87.12 \\
 & B & 60.8 & 70.24 & 73.26 & 72.12 & 76.85 & 72.62 & 76.17 & 73.26 & 80.42 & 69.10 & 71.17 & 70.40 & 76.61 \\
\addlinespace[2pt]
tgbl-comment & A & 38.6 & 65.76 & 68.93 & 65.48 & 73.43 & 68.09 & 72.58 & 68.07 & 75.76 & 78.03 & 75.23 & 77.44 & 81.33 \\
 & B & 61.4 & 23.99 & 75.09 & 26.46 & 77.35 & 27.81 & 79.37 & 27.20 & 81.41 & 63.09 & 64.49 & 63.04 & 84.06 \\
 
\bottomrule
\end{tabular}\\[2pt]
\parbox{0.92\textwidth}{\footnotesize Share: queries in the regime (\%), by $h$ over all queries. Queries with several positives are included. U, H, HC: raw MRR; U decl.: U scored by the declared target.}
\end{table*}

\subsection{TGB Lists: Raw and Declared Targets}\label{sec:tgbexp}
Table~\ref{tab:tgb} reports the results on the four TGB datasets. When the count rankers are scored raw on the shipped lists, uncorrected historical negatives give large gains, and H exceeds U by about 23 and 33 points on tgbl-review and tgbl-comment, respectively. However, on uniform lists, the same H models trail U on all four TGB datasets. The gain on the shipped lists arises because few test positives of tgbl-review and tgbl-comment are repeats (Table~\ref{tab:mech}). Hence, the historical candidates in their lists are almost always negatives, and any score that demotes them gains. From Table~\ref{tab:regime}, it can be observed that this gain lies almost entirely in regime B on tgbl-comment and in regime A on tgbl-review, which holds 98\% of its queries. On tgbl-coin, where 58\% of positives are repeats, the small overall gain of the log-linear ranker hides a loss in regime A and a gain in regime B. This pattern is expected from Corollary~\ref{cor:gap}, since in regime A, the uncorrected offset demotes historical candidates by up to 3 nats more than the declared target, whereas in regime B, it does so by only about 0.1. However, the MLP gains in regime A as well, which the corollary does not exclude, because it compares two optima and not two trained models. In all cases, the gain depends on the lists and on the repeat rate, and hence it is not evidence of a better estimate of $\ps$.

To account for the lists, we also scored the count rankers by the declared target of \eqref{eq:pit}. Here, $n$ is taken as the number of valid negatives in each list, that is, those that lie in the identifier range of the dataset and differ from the positive, and the single-positive form is applied to all queries. This declared score removes the advantage of H over U. The U-trained count rankers then outperform the raw scores of the H-trained ones on tgbl-comment and tgbl-coin by 2.5 to 5.1 points. Under the declared target, HC performs best on both datasets, and on tgbl-review, all three conditions lie within 0.6 points of each other. On tgbl-wiki, the lists hold all 1{,}000 destinations and every inclusion probability is one, and hence the raw and declared scores coincide. Taking $N$ as the range of destination identifiers instead of the observed destinations changes the declared MRR of the U-trained log-linear ranker by at most 0.30 points over all queries (tgbl-comment) and 0.48 points in regime B.

DyGFormer behaves differently from the count rankers under the raw score, since its H condition barely changes the raw MRR on tgbl-review, tgbl-comment, and tgbl-coin, and it costs a few points on tgbl-wiki. However, as for the count rankers, the declared target improves the MRR of its U model on all three datasets with history-mixed lists. The largest gain is 14 points on tgbl-comment, and about 91\% of this gain lies in regime B, where \eqref{eq:pit} is the target of the blind generator rather than of the shipped lists. This gain may arise because the co-occurrence encoder of DyGFormer favors candidates from the history of the source, which make up to half of a TGB list. On the other hand, the adjustment has a cost on repeat positives, since for seed 0, it reduces their MRR on tgbl-comment from 79.52 to 61.15. The DyGFormer values use the approximation noted under Table~\ref{tab:tgb}, and rescoring seed 0 with the exact \eqref{eq:pit} changes the declared MRR by at most 0.04 points for U and HC and by at most 0.43 points for H.

\subsection{Shortcut Learning From the Lists of the Generator}\label{sec:gen}
To test whether a ranker learns the composition when it can, we compared the rankers trained on whole lists of the TGB (G) and blind (Gb) generators. Table~\ref{tab:gen} reports these rankers, together with two rankers that are trained on sampled negatives and scored by the declared target. As shown in Section~\ref{sec:theory}, a per-candidate ranker cannot read $\kappa$ whichever lists it is trained on. The results confirm this, since the per-candidate rankers trained on G and Gb lists differ by at most 0.07 points over all queries, and their MRR on regime-B queries changes little between shipped and blind lists.

The theory also predicts that a per-candidate ranker trained on blind lists learns the declared target (Corollary~\ref{cor:train}), and the results are consistent with this. Over all queries, the log-linear ranker trained on blind lists is at most one point above the U-trained ranker under the declared target, and part of this margin may come from its additional history indicator. In comparison, the raw MRR of the same U-trained ranker is only 75.00 on tgbl-coin and 40.11 on tgbl-comment. Hence, the declared target recovers most of the gain of generator-matched training without retraining.

\begin{figure}[!t]
\centering
\includegraphics[width=\columnwidth]{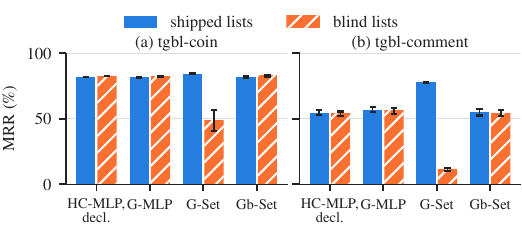}
\caption{MRR on the repeat positives of regime B on shipped and on blind lists, mean $\pm$ SD over three seeds.}\label{fig:short}
\end{figure}

\begin{table*}[!t]
\caption{Rankers trained on lists of the TGB (G) or blind (Gb) generator: test MRR (\%), mean $\pm$ SD over three seeds}\label{tab:gen}
\centering\footnotesize
\setlength{\tabcolsep}{4pt}
\begin{tabular}{@{}llrrrrrrr@{}}
\toprule
& & \multicolumn{4}{c}{Shipped lists} & \multicolumn{3}{c}{Blind lists}\\
\cmidrule(lr){3-6}\cmidrule(l){7-9}
Dataset & Ranker & All & B, all & B, repeat & B, new & B, all & B, repeat & B, new\\
\midrule
\multirow{8}{*}{tgbl-coin} & U, decl. & 80.24$\pm$0.01 & 76.85$\pm$0.02 & 79.14$\pm$0.02 & 72.21$\pm$0.08 & 77.32$\pm$0.02 & 79.82$\pm$0.02 & 72.25$\pm$0.08 \\
 & HC-MLP, decl. & \textbf{85.22}$\pm$0.06 & \textbf{81.31}$\pm$0.11 & 82.06$\pm$0.13 & \textbf{79.80}$\pm$0.57 & \textbf{81.65}$\pm$0.10 & 82.53$\pm$0.16 & \textbf{79.85}$\pm$0.58 \\
 & G & 81.30$\pm$0.01 & 78.68$\pm$0.01 & 80.96$\pm$0.01 & 74.04$\pm$0.01 & 78.99$\pm$0.01 & 81.43$\pm$0.02 & 74.06$\pm$0.02 \\
 & Gb & 81.23$\pm$0.00 & 78.60$\pm$0.00 & 81.14$\pm$0.02 & 73.45$\pm$0.03 & 78.93$\pm$0.01 & 81.63$\pm$0.02 & 73.46$\pm$0.03 \\
 & G-MLP & 85.00$\pm$0.04 & 80.92$\pm$0.04 & 81.55$\pm$0.36 & 79.64$\pm$0.85 & 81.23$\pm$0.01 & 81.99$\pm$0.42 & 79.69$\pm$0.87 \\
 & Gb-MLP & 84.94$\pm$0.07 & 80.85$\pm$0.11 & 81.94$\pm$0.49 & 78.62$\pm$1.31 & 81.18$\pm$0.08 & 82.42$\pm$0.54 & 78.67$\pm$1.30 \\
 & G-Set & 80.27$\pm$5.65 & 75.33$\pm$7.62 & \textbf{84.44}$\pm$0.13 & 56.86$\pm$22.79 & 51.32$\pm$12.66 & 48.55$\pm$7.74 & 56.94$\pm$22.80 \\
 & Gb-Set & 85.15$\pm$0.19 & 81.08$\pm$0.34 & 82.09$\pm$0.86 & 79.02$\pm$1.21 & 81.52$\pm$0.20 & \textbf{82.73}$\pm$0.81 & 79.07$\pm$1.22 \\
\addlinespace[2pt]
\multirow{8}{*}{tgbl-comment} & U, decl. & 75.84$\pm$0.03 & 77.35$\pm$0.05 & 60.75$\pm$0.34 & 78.37$\pm$0.05 & 77.34$\pm$0.05 & \textbf{60.54}$\pm$0.36 & 78.36$\pm$0.05 \\
 & HC-MLP, decl. & \textbf{79.76}$\pm$0.02 & \textbf{82.17}$\pm$0.03 & 54.61$\pm$1.77 & \textbf{83.86}$\pm$0.14 & \textbf{82.14}$\pm$0.03 & 53.65$\pm$1.84 & \textbf{83.88}$\pm$0.14 \\
 & G & 76.83$\pm$0.01 & 79.41$\pm$0.01 & 49.92$\pm$0.12 & 81.21$\pm$0.01 & 79.37$\pm$0.01 & 48.97$\pm$0.13 & 81.22$\pm$0.01 \\
 & Gb & 76.81$\pm$0.01 & 79.38$\pm$0.00 & 50.50$\pm$0.04 & 81.15$\pm$0.01 & 79.34$\pm$0.00 & 49.57$\pm$0.04 & 81.16$\pm$0.00 \\
 & G-MLP & 79.35$\pm$0.25 & 81.78$\pm$0.25 & 56.92$\pm$1.98 & 83.30$\pm$0.38 & 81.75$\pm$0.25 & 55.98$\pm$2.08 & 83.32$\pm$0.38 \\
 & Gb-MLP & 79.41$\pm$0.22 & 81.82$\pm$0.24 & 57.24$\pm$1.85 & 83.33$\pm$0.37 & 81.79$\pm$0.24 & 56.34$\pm$1.92 & 83.34$\pm$0.36 \\
 & G-Set & 77.04$\pm$0.98 & 80.06$\pm$1.21 & \textbf{77.70}$\pm$0.14 & 80.20$\pm$1.29 & 76.24$\pm$1.18 & 11.13$\pm$1.01 & 80.23$\pm$1.29 \\
 & Gb-Set & 79.65$\pm$0.02 & 82.09$\pm$0.03 & 54.99$\pm$2.58 & 83.75$\pm$0.15 & 82.06$\pm$0.06 & 54.23$\pm$2.41 & 83.77$\pm$0.15 \\
\addlinespace[2pt]
\multirow{8}{*}{tgbl-review} & U, decl. & 51.53$\pm$0.23 & 58.31$\pm$0.21 & \textbf{4.23}$\pm$0.14 & 58.43$\pm$0.21 & 58.59$\pm$0.20 & \textbf{4.41}$\pm$0.70 & 58.71$\pm$0.20 \\
 & HC-MLP, decl. & 52.93$\pm$0.01 & 59.75$\pm$0.05 & 1.77$\pm$0.02 & 59.87$\pm$0.05 & 60.18$\pm$0.03 & 1.73$\pm$0.02 & 60.31$\pm$0.03 \\
 & G & 52.23$\pm$0.00 & 58.66$\pm$0.02 & 1.81$\pm$0.00 & 58.79$\pm$0.02 & 59.05$\pm$0.03 & 1.78$\pm$0.00 & 59.18$\pm$0.03 \\
 & Gb & 52.22$\pm$0.01 & 58.63$\pm$0.03 & 1.81$\pm$0.00 & 58.76$\pm$0.03 & 59.04$\pm$0.04 & 1.78$\pm$0.00 & 59.17$\pm$0.04 \\
 & G-MLP & 53.10$\pm$0.01 & 60.02$\pm$0.05 & 1.74$\pm$0.00 & 60.15$\pm$0.05 & 60.42$\pm$0.05 & 1.70$\pm$0.01 & 60.55$\pm$0.05 \\
 & Gb-MLP & 53.10$\pm$0.01 & \textbf{60.05}$\pm$0.07 & 1.73$\pm$0.01 & \textbf{60.18}$\pm$0.07 & \textbf{60.46}$\pm$0.05 & 1.69$\pm$0.01 & \textbf{60.59}$\pm$0.05 \\
 & G-Set & \textbf{53.21}$\pm$0.06 & 59.42$\pm$0.51 & 1.80$\pm$0.08 & 59.55$\pm$0.51 & 59.66$\pm$0.57 & 1.74$\pm$0.06 & 59.79$\pm$0.57 \\
 & Gb-Set & \textbf{53.21}$\pm$0.03 & 59.39$\pm$0.35 & 1.88$\pm$0.13 & 59.51$\pm$0.34 & 59.60$\pm$0.40 & 1.79$\pm$0.12 & 59.73$\pm$0.40 \\
 
\bottomrule
\end{tabular}\\[2pt]
\parbox{0.92\textwidth}{\footnotesize B: regime B. Repeat and new positives in regime B make up 40.7\% and 20.1\% of the test queries of tgbl-coin, 3.5\% and 57.9\% of tgbl-comment, and 0.004\% and 1.8\% of tgbl-review. U, decl. and HC-MLP, decl.: U-trained log-linear ranker and HC-trained MLP scored by $s-\log\pit$. Set: list-aware DeepSets ranker. Bold: the best value in each column and dataset.}
\end{table*}

In contrast, the list-aware ranker learns to read the composition, as predicted by Proposition~\ref{prop:comp}. When trained on G lists, it reaches 77.70 on the regime-B repeat positives of the shipped tgbl-comment lists, against 56.92 for the G-MLP, and 84.44 against 81.55 on tgbl-coin. However, on blind lists, the composition no longer marks the repeats, and its MRR on the same positives falls to 11.13 and 48.55, that is, by 66.6 and 35.9 points, respectively (Fig.~\ref{fig:short}). Its MRR on new positives is unchanged, because the blind lists, like the shipped ones, hold $\kappa=n/2$ when the positive is new. Hence, the G-Set ranker has learned the composition shortcut, which does not pay over all queries even on the lists that keep the leak. The G-Set ranker stays below the G-MLP on both datasets, and on tgbl-coin, it is also unstable across seeds. When the same ranker is trained on blind lists, it has no shortcut to learn in regime B, and there it keeps its accuracy on both kinds of lists. In regime A, the Gb lists are not blind, but we find no sign that the ranker reads their composition either. From shipped to blind lists, its MRR on tgbl-coin rises by 1.15 points, which is close to the 1.10 points of the per-candidate Gb-MLP.

However, training on whole lists is not needed for this accuracy. The MLP trained with corrected historical negatives and scored by the declared target is level with the Gb-Set ranker on tgbl-coin and tgbl-comment, both over all shipped queries and on the blind lists of regime B (Table~\ref{tab:gen}). This is expected, since the best ranking of a blind list is per-candidate (Section~\ref{sec:blind}). On tgbl-comment, the U-trained DyGFormer is even higher under the declared target (83.01, on every second query).

Finally, we measured what the leak is worth when it is read on purpose. For this, we combined the U-trained log-linear ranker of seed 0 with the probe, which places the group indicated by $\kappa$ first and keeps the order of the trained score within each group. On the regime-B queries with one positive, reading $\kappa$ raises its raw MRR from 24.63 to 57.87 on tgbl-review, from 68.56 to 82.34 on tgbl-coin, and from 23.99 to 82.39 on tgbl-comment. However, its declared MRR on the same queries is already 57.51, 75.73, and 77.30, respectively, without reading the list. Since $\pit$ is constant within each group, reading $\kappa$ leads to the same final values from both scores. Hence, over the declared target, it adds at most 6.6 points to this ranker on these queries (tgbl-coin), and at most 4.4 points to the U-trained MLP. Most of the raw gain therefore comes from accounting for the inclusion probability.

\section{Conclusion}\label{sec:conclusion}
In this paper, we have shown that the history-mixed lists of TGB reveal, through their composition, whether the positive is a repeat when the source has a long training history. This holds for about 61\% of the test queries of tgbl-comment and tgbl-coin, and it arises because the generator fixes the number of historical negatives. To remove this leak, we have proposed generators that fix the number of historical candidates instead. These generators hide the composition and give the list a closed-form posterior. We have also shown that a list-aware ranker trained on the lists of the TGB generator learns this composition as a shortcut. On the affected repeat positives, it loses up to 66.6 points when the composition is hidden, whereas training on blind lists keeps its accuracy on both kinds of lists. Uncorrected historical negatives give the log-linear and MLP rankers an offset, which the lists of tgbl-review and tgbl-comment reward and uniform lists penalize. Subtracting the log sampling probability removes this offset for the MLP, but only in part for the misspecified log-linear ranker. In practice, whole lists are not needed for training, since an MLP trained with corrected historical negatives and scored by the declared target is level with the best whole-list ranker on tgbl-coin and tgbl-comment.

\section*{Acknowledgment}
The author used Claude (Anthropic), an AI assistant, for implementation, analysis and drafting. The author has reviewed all the content and takes full responsibility for it.

\bibliographystyle{IEEEtran}
\bibliography{refs_p2}

\end{document}